\documentclass[11pt,a4paper]{article}
\usepackage[a4paper,left=24mm,right=24mm,top=23mm,bottom=23mm,headheight=14pt,headsep=6mm,footskip=12mm]{geometry}
\usepackage{amsmath,amssymb,graphicx,booktabs,xcolor,caption,fancyhdr,microtype}
\usepackage{fontawesome5}
\usepackage{hyperref}
\definecolor{ink}{HTML}{1C2D3E}
\definecolor{accent}{HTML}{006D61}
\definecolor{quiet}{HTML}{536274}
\hypersetup{colorlinks=true,linkcolor=accent,citecolor=accent,urlcolor=accent,
  pdftitle={Learning Recurrent Dynamics with Training-Time Memory Kernel Attention},
  pdfauthor={Sungwoo Goo, Hwi-yeol Yun, Sangkeun Jung}}
\fancypagestyle{firstpage}{%
  \fancyhead{}
  
  \fancyfoot[L]{\small\sffamily\href{https://github.com/swgoo/mka}{%
    \textcolor{black}{\faGithub}\hspace{0.4em}github.com/swgoo/mka}}
}

\newcommand{\GDN}{\ensuremath{\mathrm{GDN}^{\pm}}}
\newcommand{\unit}{\operatorname{unit}}
\newcommand{\capr}{\operatorname{cap}}
\newcommand{\lead}[1]{\par\noindent\textbf{#1}\enspace}
\newcommand{\pp}{\ensuremath{\,\mathrm{pp}}}
\newcommand{\arxiv}[1]{\href{https://arxiv.org/abs/#1}{arXiv:#1}}
\begin{document}
\thispagestyle{firstpage}
\begin{center}
  \vspace*{-36pt}
  {\LARGE\bfseries\color{ink}Learning Recurrent Dynamics with\\[3pt]
  Training-Time Memory Kernel Attention\par}
  \vspace{5pt}
  {\large Sungwoo Goo$^{1}$ \qquad Hwi-yeol Yun$^{1}$ \qquad Sangkeun Jung$^{2}$\par}
  {\small\linespread{1}\selectfont
   $^{1}$College of Pharmacy, Chungnam National University\\
   $^{2}$Department of Computer Science \& Engineering, Chungnam National University\\
   Daejeon, Republic of Korea\\
   \texttt{swgoo91@gmail.com, hyyun@cnu.ac.kr, hugmanskj@gmail.com}\par}
\end{center}

{\linespread{0.95}\selectfont
\begin{abstract}
In a delta-rule memory, updating one key can erase information stored
under another. We introduce memory kernel attention (MKA) to help recurrent networks
learn to protect earlier writes during repeated edits. In the top
recurrent layer of a Gated DeltaNet variant, MKA attends separately to
past write keys and values. The retrieved vectors make bounded corrections
to the current write, changing both what the layer erases and what it
stores. We anneal the correction strength to zero and train for the
final 10k of 40k updates with the original recurrence alone.
In a synthetic recall task, we sample the untouched key's position uniformly
from the first quarter of the initial writes and weight all queries equally
during training. We evaluate retention after revising 47 of 48 keys
32 times each. Each test pair differs only in the untouched value.
Success requires recalling that value correctly in both streams.
Across 30 matched seeds, training with MKA raises mean strict recall
from 88.57\% to 92.92\%, with gains on 28 seeds. After we restore the
edited keys to their initial values, strict recall averages 89.44\%
for the baseline and 93.31\% for the model trained with MKA.
Blocking gradients from MKA to past writes preserves most of the
gain after edits (4.08 percentage points compared with 4.35 under
full backpropagation).
These results show that access to past writes during training can improve
retention even when inference relies entirely on the recurrent state.
\end{abstract}}
\vspace*{-10pt}

\section{Introduction}
A memory can recall almost every recent edit while losing the one fact
that nobody edited. In our main test, 47 of 48 keys receive
repeated updates. A recurrent baseline answers 99.89\% of queries about those
keys correctly. The remaining key accounts for only one term in the training
loss, yet it tests whether an old association survives about 1.5k subsequent edits.
Hu et al.~\cite{hu} traced this failure to interference in delta-rule updates
and studied the capacity of alternative write rules.

We keep the inference rule fixed and ask how much retention can improve
through training alone. We intervene where a layer decides what to erase
and what to write. A later write can consult earlier
write vectors, but the network must still encode the result in its recurrent
state. We anneal the correction to zero during training and omit the
lookup and its parameters at evaluation. This separates the effect of training with access to history
from the benefit of retrieving a fact at test time.

\begin{center}
\includegraphics[width=\linewidth]{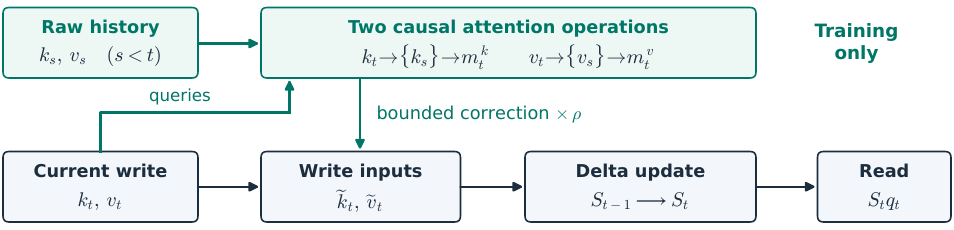}
\captionof{figure}{\textbf{MKA in the top recurrent layer.}
The upper path reads uncorrected writes strictly before time $t$. Its only
output changes the inputs to the delta update. At zero strength the lower path
uses $(k_t,v_t)$ directly and requires no history buffer.}
\label{fig:method}
\end{center}
\vspace{-6pt}

We measure how retention changes with the number of edits and the position
of the protected write. We test whether gradients through past writes
explain the gain and compare training outcomes across matched seeds.
\newpage
\section{Related work and motivation}
\label{sec:related}
An early write can matter to a query thousands of steps later. During the
intervening edits, the training data tell us the new value of each edited
key, but they never specify what the recurrent state should contain.
This leaves two design choices. What information should guide an update,
and how should the network learn from it?

\lead{Editing an associative memory.}
The fast-weight view of linear attention treats each token as an instruction
that modifies a matrix~\cite{schlag}. The delta rule writes a prediction
error at a key~\cite{delta}, and Gated DeltaNet adds control over how much
of the previous state to retain~\cite{gdn}. Hu et al.~\cite{hu} show why
editing one association can degrade others. Their Exact-Diff reference can
cancel earlier writes at stable keys given the exact superseded values.
In our task, each edit supplies only the key and its new value.
During training, MKA uses earlier keys to adjust the direction of
erasure and writing, and earlier values to refine the new content.

\lead{Memory kernels.}
In the work of Zwanzig and Mori~\cite{zwanzig,mori}, eliminating degrees
of freedom can leave an explicit dependence on the past in the dynamics
of the retained variables. A memory kernel weights that history, for
example through a term of the form $\int_0^t K(t-s)a(s)\,ds$.
MKA applies the same idea to a sequence of writes. Each channel
contributes a discrete history term $\sum_{s<t} w_{ts}x_s$ to the
current update. Through the task loss, the model learns how to weight
each past write based on its content, the current write and their
relative position.

\lead{Homotopy-based training.}
Ko et al.~\cite{ko} couple a neural ordinary differential equation to an
observed trajectory. The coupling pulls the simulated trajectory toward
the observations. Reducing its strength to zero in stages lets each fit
initialize the next. We borrow this idea of gradually withdrawing
assistance. MKA derives the correction from the model's own past writes.
We keep the task loss unchanged as we anneal the correction strength
to zero. Training then continues with the recurrence alone.

\lead{Learning what to retain.}
Supervised Memory Training (SMT)~\cite{smt} uses a Transformer encoder to
map a prefix to a memory $m_t$. A decoder learns to predict future outputs
from this memory and the subsequent inputs. A dynamics loss trains the
recurrent update to predict $m_{t+1}$ from $(m_t,x_{t+1})$ and encourages
the jointly trained encoder to produce states that admit such updates.
This allows one-step supervision without unrolling the recurrent network.
With MKA, the model learns what to retain from the loss on the final
queries. Each query tests whether the relevant value remains accessible
after the intervening writes.

\lead{Credit across distant events.}
Trinh et al.~\cite{trinh} give intermediate states a local learning signal
by asking the network to reconstruct past inputs or predict future ones.
Ke et al.~\cite{sab} use attention to select which past states receive
credit from a later error. With MKA, gradients from the final queries
reach earlier writes through both the recurrent transitions and the
attention lookup. Section~\ref{sec:history} examines the contribution
of the lookup by blocking only its gradients to past writes.
\begin{center}
\small
\captionof{table}{\textbf{Training strategies for recurrent memory dynamics.}
We compare how each method introduces additional information during training
and where it intervenes in the learning of recurrent dynamics.}
\label{tab:related}
\begin{tabular*}{\linewidth}{@{\extracolsep{\fill}}lll@{}}
\toprule
Method & Source of information & Point of intervention \\
\midrule
Trinh et al.~\cite{trinh} & Past or future inputs & Auxiliary sequence losses \\
Ke et al.~\cite{sab} & Selected hidden states & Temporal credit assignment \\
Ko et al.~\cite{ko} & Observed trajectory & Dynamical feedback \\
SMT~\cite{smt} & Encoder memory labels & State transition supervision \\
\textbf{MKA} & \textbf{Earlier write keys and values} & \textbf{Recurrent write dynamics} \\
\bottomrule
\end{tabular*}
\end{center}

\newpage
\section{Temporary attention over recurrent writes}
\label{sec:method}

\lead{Recurrent backbone.}
Delta-rule memories store associations in a matrix of fast
weights~\cite{schlag,delta,gdn}. We use a three-layer Gated DeltaNet
variant, \GDN. We fix multiplicative decay $\alpha=1$ and
set $\beta_t=2\sigma(b_t)$, allowing negative transition eigenvalues
as in Grazzi et al.~\cite{grazzi}. In each head, linear projections of
the normalized layer input give unit query $q_t$, unit key $k_t$, value $v_t$ and gate
logit $b_t$. With $S_0=0$, the unassisted write and read are
\begin{equation}
  S_t=S_{t-1}+\beta_t(v_t-S_{t-1}k_t)k_t^\top,\qquad o_t=S_tq_t .
  \label{eq:update}
\end{equation}

\lead{How a value correction reaches a later read.}
For a single head, fix the projected sequence and perturb just $v_t$ by
$\delta v_t$. Put $A_j=I-\beta_j k_j k_j^\top$. Iterating
Eq.~\eqref{eq:update} gives the exact change in a later read at $r>t$,
\begin{equation}
 \delta o_r=\beta_t\,\delta v_t
       \big(k_t^\top A_{t+1}\cdots A_r q_r\big).
 \label{eq:survive}
\end{equation}
Every intervening write direction enters the scalar factor. A correction
that is useful at time $t$ can thus become invisible by time $r$. In the
full network the future keys, gates and queries may also change.

\lead{Why the write direction matters.}
Consider two states that differ by $D_{t-1}$ before an identical write.
Subtracting the two updates gives $D_t=D_{t-1}(I-\beta_t k_tk_t^\top)$.
Expanding the squared Frobenius norm and using $k_t^\top k_t=1$ yields
\begin{equation}
 \|D_t\|_F^2=\|D_{t-1}\|_F^2-
       \beta_t(2-\beta_t)\|D_{t-1}k_t\|_2^2 .
 \label{eq:interference}
\end{equation}
The transition has spectral norm one, yet a particular difference can shrink
at every edit. A key orthogonal to the row space of $D_{t-1}$ preserves the
difference exactly. This calculation motivates intervening in the write.
It applies to matched projections in an isolated head. In a stack, changing
one fact can also change later projections through lower layers.

\lead{Two causal memory kernels.}
In the last layer, each head stores raw writes for
$\mathcal H_t=\{s:1\leq s<t,\ t-s\leq W\}$.
For channel $c\in\{k,v\}$ let $x_t^k=k_t$, $x_t^v=v_t$ and
$u_t^c=\unit(x_t^c)$, where $\unit(x)=x/\max(\|x\|_2,10^{-8})$.
Each channel searches its own history. We add a query-dependent rotary term
to the cosine score, using rotations $R_t$ with base $10^4$~\cite{rope}.
\begin{align}
 z_t^c &= P_c u_t^c/\max(1,\|P_c u_t^c\|_2), \nonumber\\
 \ell^c_{ts} &= \big[(u_t^c)^\top u_s^c+
            \lambda (R_t z_t^c)^\top R_s u_s^c\big]/\tau, \qquad
 m_t^c = \sum_{s\in\mathcal H_t}
    \operatorname{softmax}_{\mathcal H_t}(\ell^c_{t\cdot})_s\,x_s^c .
 \label{eq:lookup}
\end{align}
We use $W=1600$, $\lambda=0.30$ and $\tau=0.20$. Only the current query
has a learned map $P_c$, initialized to zero independently for each head
and channel. Value similarity uses normalized vectors and returns raw values.
An empty history leaves the write unchanged.

\lead{Bounded corrections.}
Define $\capr(x,r)=x\min(1,r/\max(\|x\|_2,10^{-8}))$.
At training strength $\rho$ we substitute
\begin{equation}
 \widetilde k_t=\unit(k_t+\rho m_t^k),\qquad
 \widetilde v_t=v_t+\rho\,\capr(m_t^v,\|v_t\|_2)
 \label{eq:correct}
\end{equation}
in Eq.~\eqref{eq:update}, including both occurrences of the write key.
The read query and gate are unchanged. Since $m_t^k$ is a convex combination
of unit keys, the key perturbation before normalization has norm at most
$\rho$. The value perturbation has norm at most $\rho\|v_t\|_2$.
These are local bounds. They allow informative retrieval and do not bound
the accumulated change in the learned trajectory.

\lead{Removal.}
The two $64\times64$ maps per head add about 33k training parameters.
Here the window covers every training prefix, so attention requires
$O(T^2 d)$ work per head at length $T$ and width $d$.
At $\rho=0$ we bypass Eq.~\eqref{eq:lookup} entirely.

\newpage
\section{A controlled test of retention through edits}
\label{sec:task}
\lead{Streams of writes.}
We adapt the untouched-fact and rollback tests of Hu et al.~\cite{hu}.
We sample $N$ distinct key IDs from 256 possibilities and independently
assign each a uniform value from 32 classes. We designate one key as
protected and insert its initial write at a uniformly sampled position in
$1,\ldots,N/4$. Each of $R$ revision passes visits every other key exactly
once in a fresh random order, choosing uniformly among the 31 values different
from its current value. A rollback appends a shuffled pass restoring those
$N-1$ keys to their initial values when $R>0$. The model receives only
the new key and value at each write. There is no protection flag, explicit
old value, or signal marking pass boundaries.

\begin{center}
\small
\begin{tabular*}{\linewidth}{@{\extracolsep{\fill}}l l l l l@{}}
\toprule
Stream & Initial writes & Revision 1 & Revision 2 & Rollback \\
\midrule
$a$ & $B5\ \mathbf{A3}\ C7\ D2\ \cdots$ & $C4\ D6\ B8$ & $B1\ D7\ C9$ & $D2\ B5\ C7$ \\
$b$ & $B5\ \mathbf{A9}\ C7\ D2\ \cdots$ & $C4\ D6\ B8$ & $B1\ D7\ C9$ & $D2\ B5\ C7$ \\
\bottomrule
\end{tabular*}
\captionof{table}{\textbf{Excerpt from a 48-key pair.} We show four keys. The sampled
position of A is 2. Its correct answer remains 3 in $a$ and 9 in $b$.}
\label{tab:example}
\end{center}

\lead{Queries and supervision.}
A write sums learned key and value embeddings. After all writes, we query
each key independently. Starting from its embedding, a query reads each
layer's final state using the usual query projection, output projection and
feed-forward sublayer. Queries cannot modify the state or see each other.
A classifier predicts the value. We minimize uniform cross-entropy over
keys on single streams. Only evaluation uses counterfactual pairs.

\lead{Strict paired recall.}
For each held-out stream $a$ we construct $b$ by changing only the protected
value to a distinct random alternative. Let $y_i^j$ and $\hat y_i^j$ be
the target and prediction for that key in stream $j$ of pair $i$. We report
\begin{equation}
  C= \frac{100}{M}\sum_{i=1}^{M}
   \mathbf{1}\{\hat y_i^a=y_i^a\}\,\mathbf{1}\{\hat y_i^b=y_i^b\}.
  \label{eq:metric}
\end{equation}
A deterministic predictor that ignores the differing write scores zero.
We measure $C$ after edits and after rollback. Updated recall is accuracy
on the other $N-1$ keys in stream $a$ after edits.

\lead{Training protocol.}
We shuffle the Cartesian product of $N\in\{8,16,24,32,48\}$,
$R\in\{0,1,2,4,8,16,32\}$ and rollback on or off, taking one batch of 32
examples per cell before reshuffling. Our main condition $(48,32)$ has
about 1.55k writes, or 1.60k with rollback. Each model has width 128, four
heads per layer with $d_k=d_v=64$, pre-norm residual blocks and a width-512
SwiGLU. We initialize the gate with zero weights and bias $-\log 3$,
giving $\beta=0.5$. There is no sliding-window attention.

The main arms use 40k AdamW updates with full backpropagation through time
(BPTT), weight decay 0.01, gradient clipping at norm 1, a 1k-step warmup
to $3\cdot10^{-4}$ and cosine decay to $3\cdot10^{-5}$. MKA ramps
$\rho$ linearly to 0.30 over the warmup, holds it through 20k and
anneals it to zero along a half cosine from 20k to 30k. The last
10k updates use only the recurrence. We use BF16 mixed precision and a chunked
delta-rule kernel~\cite{delta} on an RTX 4090. Both arms have about 1.03M
parameters at inference.

\lead{What the comparison holds fixed.}
We match 30 seeds (42--71) across the two training conditions. For each
pair of runs we verify the hashes of the initial backbone, training stream,
validation inputs and test inputs. We also check the learning rates and
the counts of protected positions throughout training. We use the last
checkpoint in every run. At evaluation we omit the two lookups and their
query maps. Both models then perform the same inference computation.
\newpage
\section{Retention after annealing MKA to zero}
\label{sec:results}
Both models train with a uniformly random protected position in the
first 25\% of initial writes. We evaluate 256 pairs at 48 keys and 32 revision passes. Each of
the first 12 positions occurs 21 or 22 times. Both models see the same
pairs for all seeds. Training with MKA improves strict recall on 28 of
30 seeds after edits and 28 after rollback. Mean gains are 4.35 and
3.87 percentage points (pp), respectively. Appendix~\ref{app:seeds}
reports individual results.

\begin{center}
\small
\captionof{table}{\textbf{Final recall at 48 keys and 32 revision passes.}
Scores are percentages (mean $\pm$ SD). Changes are paired percentage
points (pp). Wins count seeds with a strictly positive change.}
\label{tab:main}
\begin{tabular*}{\linewidth}{@{\extracolsep{\fill}}lcccc@{}}
\toprule
Outcome & \GDN & MKA off & Change [95\% interval] & Wins \\
\midrule
Strict recall & $88.57\pm3.41$ & $92.92\pm3.33$ & $+4.35\ [3.22,5.51]$ & 28/30 \\
After rollback & $89.44\pm3.79$ & $93.31\pm3.64$ & $+3.87\ [2.81,4.96]$ & 28/30 \\
Updated recall & $99.89\pm0.06$ & $99.91\pm0.04$ & $+0.02\ [0.01,0.04]$ & 20/30 \\
\bottomrule
\end{tabular*}
\end{center}

\begin{center}
\includegraphics[width=\linewidth]{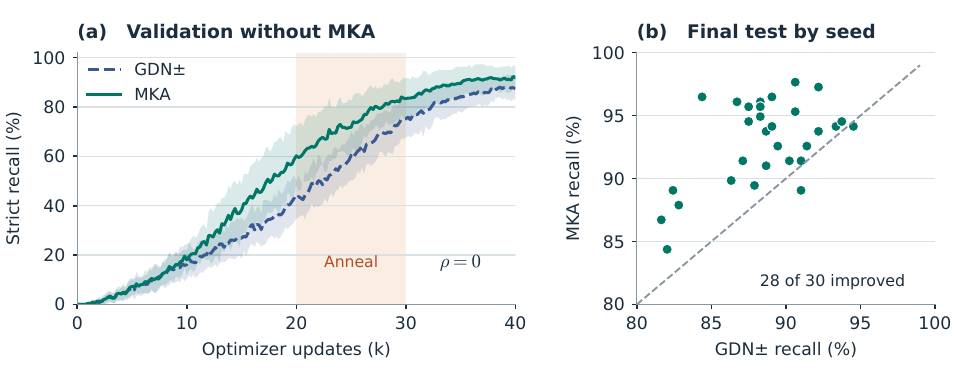}
\captionof{figure}{\textbf{Both models are evaluated without MKA.}
(a) Mean and one sample SD across 30 seeds on 64 validation pairs.
The shaded vertical band marks annealing during training.
(b) Each point shows one matched seed on the final test. Points above
the diagonal favor training with MKA.}
\label{fig:learning}
\end{center}

\lead{Learning curves.}
At the start of annealing (20k updates), mean validation recall
without MKA is 60.21\% for the MKA model and 42.24\% for \GDN.
When $\rho$ reaches zero at 30k, the scores are 83.39\% and 75.16\%.
Over the final 10k updates both models train without MKA and reach
91.88\% and 87.40\%, respectively. Each comparison matches optimizer
steps and training examples within each seed.

In a separate experiment, holding $\rho=0.30$ from the end of warmup
through 40k and disabling MKA only at evaluation also improved strict
recall over \GDN{} (Appendix~\ref{app:seeds}, Table~\ref{tab:removal}).

\lead{Uncertainty.}
We compute one accuracy per training seed and report sample SDs.
For each contrast we resample 30 seed pairs with replacement 50k
times, recomputing the statistic in each draw. We report the 2.5th and
97.5th percentiles. These exploratory intervals condition on the shared
test set and the selected design. They exclude variation from drawing
new test cases or choosing a different training configuration.

\newpage
\section{Retention across edits and initial positions}
\lead{A single protected write.}
At 48 keys and 32 passes, each edited key appears 33 times. The protected
key appears once, accounting for 0.064\% of writes. Its query receives
the same weight as any other query, or $1/48$ of the loss. Thus the input
event is rare even though every training example supplies a target for it.
We examine two factors that affect whether this single event remains
accessible at the end of the stream.

\begin{center}
\includegraphics[width=\linewidth]{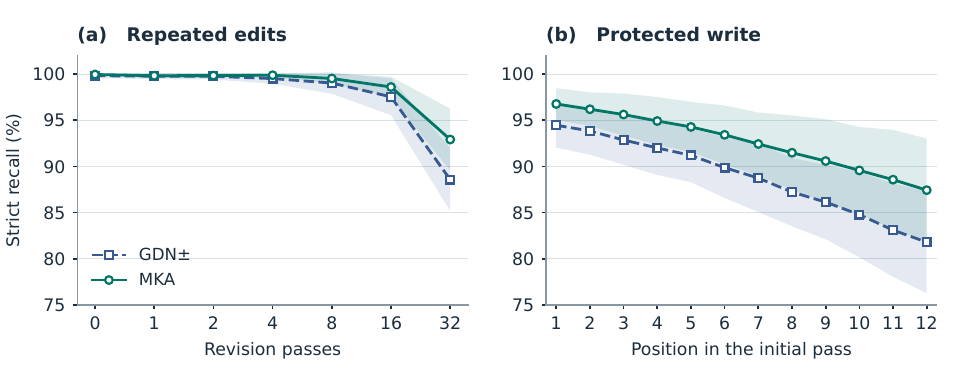}
\captionof{figure}{\textbf{Two tests at 48 keys.}
Lines show mean strict recall without MKA. Bands show one sample
SD across seeds. (a) Each tick represents a tested pass count, with
256 pairs per count. (b) We vary position only at evaluation, reusing
the same trained models and the same 32 passes for each pair.}
\label{fig:conditions}
\end{center}

\lead{Repeated edits.}
With no edits, both models score above 99.8\%. At eight passes the
gap remains below one point. The clearest separation appears between
16 and 32 passes. Over this range \GDN{} loses 8.97\pp{} of strict
recall and MKA loses 5.69\pp. The pass counts use separately drawn
streams, so these are comparisons of average difficulty across conditions.

\begin{center}
\small
\captionof{table}{\textbf{Strict recall by revision count.}
All settings occur during training. We compute changes before rounding.}
\begin{tabular*}{\linewidth}{@{\extracolsep{\fill}}rcccc@{}}
\toprule
Passes & Edits & \GDN{} (\%) & MKA off (\%) & Change (pp) \\
\midrule
0 & 0 & $99.83\pm0.27$ & $99.96\pm0.12$ & $+0.13$ \\
8 & 376 & $99.04\pm1.16$ & $99.53\pm0.54$ & $+0.49$ \\
16 & 752 & $97.54\pm1.98$ & $98.61\pm1.12$ & $+1.07$ \\
32 & 1,504 & $88.57\pm3.41$ & $92.92\pm3.33$ & $+4.35$ \\
\bottomrule
\end{tabular*}
\end{center}

\lead{Position within the initial dictionary.}
For a given pair we preserve the order of the other keys and change
only where the protected write enters the initial pass. Across positions 1--12, mean strict
recall spans 81.80--94.47\% for \GDN{} and 87.43--96.77\% for MKA.
Recall falls as the write moves later, even though the delay to the query
shortens. Mean recall improves at all 12 positions, with gains ranging
from 2.30 to 5.64\pp. The position tests reuse
the same examples and therefore provide correlated measurements.

\newpage
\section{Do gradients to past writes explain the gain?}
\label{sec:history}
A later loss can influence an earlier write through the recurrent state
and through the attention lookup. We test whether the second route is
necessary for the observed retention gain by interrupting it during
training while keeping the forward correction intact.

\lead{History-detach.}
In Eq.~\eqref{eq:lookup} we stop gradients through the historical
search vectors $u_s^c$ and the retrieved payloads $x_s^c$ for $s<t$.
The current query, its projection and the value cap remain differentiable.
Each past write still receives gradients through the recurrent updates.
At identical weights the two models produce identical forward outputs.
Training from scratch allows the weights to diverge.

\lead{Matched training schedule.}
We reuse the full-gradient checkpoints from Table~\ref{tab:main}.
For each seed we train one additional model with history detached.
Both runs use the same initial weights, training stream, protected
positions and correction schedule. Once $\rho$ reaches zero at 30k,
both runs complete 10k updates without MKA. Any difference at 40k
therefore reflects the training history of the two recurrent models.

\begin{center}
\small
\captionof{table}{\textbf{History gradients at 48 keys and 32 passes.}
Mean strict recall $\pm$ seed SD (\%) over 30 matched seeds, without MKA.
The first two rows are from Table~\ref{tab:main}.}
\label{tab:history}
\begin{tabular*}{\linewidth}{@{\extracolsep{\fill}}lcc@{}}
\toprule
Training & After edits & After rollback \\
\midrule
\GDN & $88.57\pm3.41$ & $89.44\pm3.79$ \\
MKA, full gradients & $92.92\pm3.33$ & $93.31\pm3.64$ \\
MKA, history detached & $92.64\pm4.17$ & $93.20\pm4.05$ \\
\bottomrule
\end{tabular*}
\end{center}

\begin{center}
\includegraphics[width=.94\linewidth]{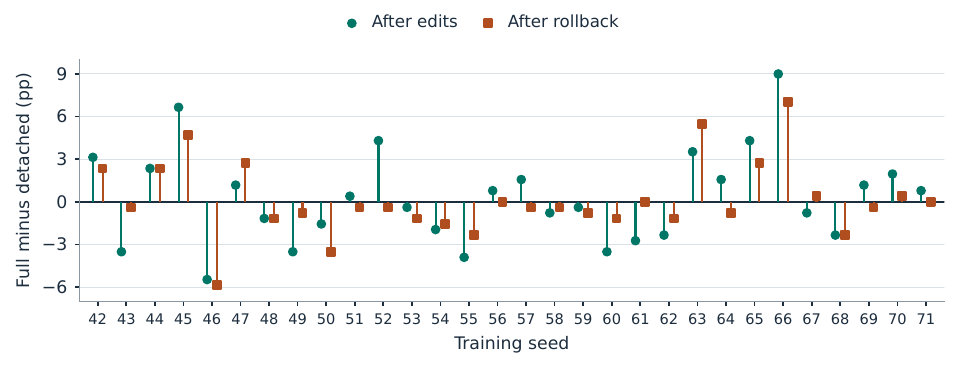}
\captionof{figure}{\textbf{Effect of allowing gradients through history.}
Each marker shows full minus detached recall for one seed. Positive
values favor full gradients. After edits each arm leads on 15 seeds.}
\label{fig:history}
\end{center}

\lead{Paired results.}
With history detached, recall exceeds \GDN{} by $4.08\pp$ after edits
(95\% interval $[2.93,5.18]$) and $3.76\pp$ after rollback
($[2.59,4.95]$). Full minus detached recall is $+0.27\pp$
$[-0.83,1.45]$ and $+0.10\pp$ $[-0.78,1.04]$, respectively.
After edits the SD difference is $-0.84\pp$ $[-2.30,1.04]$.
The gain survives blocking this route under gradual withdrawal.

\newpage
\section{Discussion}
\lead{What information survived?}
In the main experiment, both models answer over 99.8\% of queries about edited keys correctly.
The clearest gain concerns the value written once. Out of 256 pairs,
MKA yields a net gain of 11.1 correct pairs after edits and 9.9 after
rollback on average. A predictor using only the shared suffix must give
the same answer for both streams. Once we remove MKA, any
information that lets the model distinguish the two initial values
must reach the query through the recurrent states.

Rollback restores the original answers for all 48 keys but presents
only 47 of them again. The remaining key is the one we test.
The 3.87\pp{} gain on this key persists through an additional pass
that rewrites every other entry in memory.

\lead{When does the gain emerge during training?}
With MKA disabled at validation, mean strict recall first reaches
80\% at the 27.2k checkpoint for MKA and at 32.4k for \GDN{}
(Figure~\ref{fig:learning}a). The baseline closes much of the gap
as training proceeds, from 17.97\pp{} at 20k updates to 4.48\pp{}
at 40k.

\lead{Write corrections change the transitions traversed by BPTT.}
Under gradual withdrawal, MKA improved strict recall after edits by
4.08\pp{} over \GDN{} with history detached and by 4.35\pp{} with full
gradients (Table~\ref{tab:history}). This supports the view that consulting
past writes helps the recurrence learn to preserve information. Correcting
the key changes the direction of erasure (Eq.~\eqref{eq:interference}).
Correcting the value changes the signal carried to a later read
(Eq.~\eqref{eq:survive}). Crucially, the same transition matrix that
carries memory forward also propagates errors backward through its
transpose. Past writes thus influence BPTT through the corrected key
even with history detached. The relative contributions of this route
and gradients through the current query remain open.

\lead{What survives annealing?}
The gain is visible before annealing begins, when validation already
excludes the lookup. It persists after both models spend the final
quarter of training with identical update rules. This separates the
effect of earlier training from direct access to past writes at test time.

\lead{When does the task distinguish retention performance?}
At 48 keys, the gap in strict recall widens from 0.49\pp{} after
eight passes to 4.35\pp{} after 32. In a separate
experiment trained on up to 64 keys, both models exceeded 99.5\% at
32 and 48 keys, leaving little room for improvement. Testing the same
checkpoints at 64 keys revealed a 4.31\pp{} advantage for MKA
(Appendix~\ref{app:keys}). A sufficiently demanding edit sequence can
thus distinguish retention of an early write from recall of recent
updates within the training distribution.

\lead{Temporary memory kernels.}
Annealing reduces the influence of past writes while allowing the
recurrent weights to adapt. In the final phase, every improvement must
come from parameters that remain at inference. The comparison in
Appendix~\ref{app:seeds} also shows a gain after abrupt removal.
The data therefore support the value of temporary access to write
history while leaving open how best to schedule that access.

\lead{Position and language modeling.}
Moving the protected write later shortens the delay to the query,
yet recall falls for both models (Figure~\ref{fig:conditions}b).
Later writes may face more competition from existing associations.
The models could also learn to prioritize early positions.
MKA improves recall at all 12 positions, but the trend persists.
A key that occurs once also receives supervision on
every example. In language, the model must infer which details will
matter later. When local context predicts many tokens, average loss
may obscure differences in retention. A useful test would evaluate
paired examples whose answers depend on a cue outside the effective
reach of local attention.

\lead{Conclusion.}
After 1.5k edits to other keys, the model trained with MKA outperformed
\GDN{} on 28 of 30 seeds in strict recall of the untouched value.
The gain persisted through the final 10k updates without MKA.
Mean recall improved at all 12 initial positions. Temporary access to
past writes during training can thus help a recurrent model learn to
preserve an early association while updating others, with the same
state size and update rule at inference.

\clearpage
\appendix
\setcounter{table}{0}
\setcounter{figure}{0}
\renewcommand{\thetable}{\thesection\arabic{table}}
\renewcommand{\thefigure}{\thesection\arabic{figure}}
\renewcommand{\theHtable}{app.\thesection.\arabic{table}}
\renewcommand{\theHfigure}{app.\thesection.\arabic{figure}}
\fancyhead[L]{\small\sffamily\color{quiet}MKA \quad Appendix}
\section{Individual seeds and training at fixed correction strength}
\label{app:seeds}
\lead{Both schedules evaluated without MKA.}
Of 30 matched seeds, 27 improve over \GDN{} on both strict tests with
annealing and 29 with fixed correction strength.
With annealing, post-edit changes range from $-1.95$ to $+12.11\pp$ with a median
of $+4.88\pp$. The change in seed SD relative to \GDN{} is $-0.08\pp$ after edits
(95\% interval $[-0.80,0.65]$) and $-0.15\pp$ after rollback
($[-0.96,0.64]$).

\begin{center}
\includegraphics[width=\linewidth]{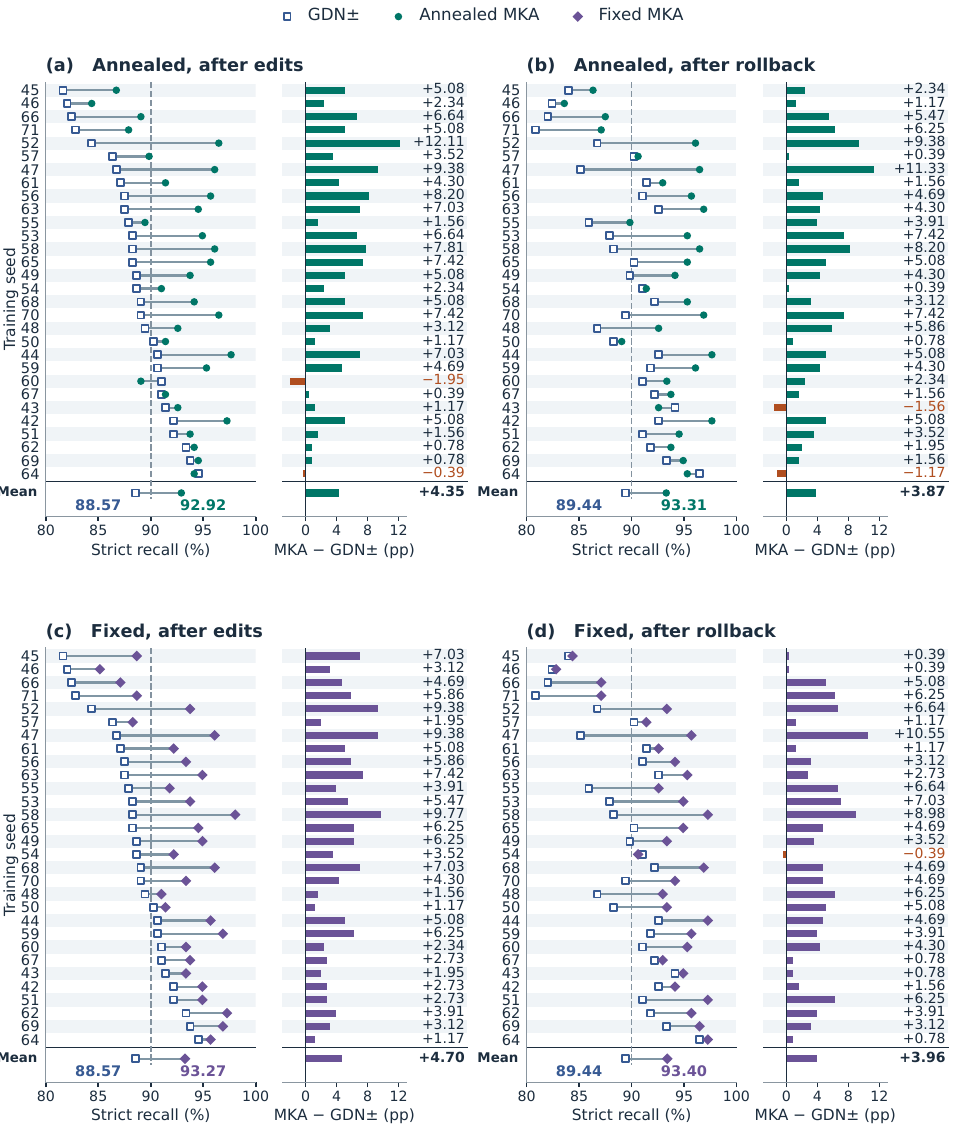}
\captionof{figure}{\textbf{Final strict recall without MKA at 48 keys and 32 passes.}
Rows follow \GDN{} recall after edits, with 30-seed means below the line.
Bars show changes from \GDN{} in percentage points, with declines in orange.
On both tests, 10 seeds reach 90\% (dashed line) with \GDN{}, 22 with
annealing and 25 with fixed strength.}
\label{fig:seeds}
\end{center}

\clearpage
\lead{Switching MKA at inference.}
Both schedules use full gradients, the same 1k warmup and the same training
examples. We evaluate each 40k checkpoint at $\rho=0$ and $\rho=0.30$ on
the same 256 pairs without further training. For annealed models, switching
MKA on restores the peak strength after 10k updates without MKA. For fixed
models, switching it off removes the correction immediately after training.
With MKA off, the fixed model beats \GDN{} on all 30 seeds after edits
and 29 after rollback.

\begin{center}
\includegraphics[width=\linewidth]{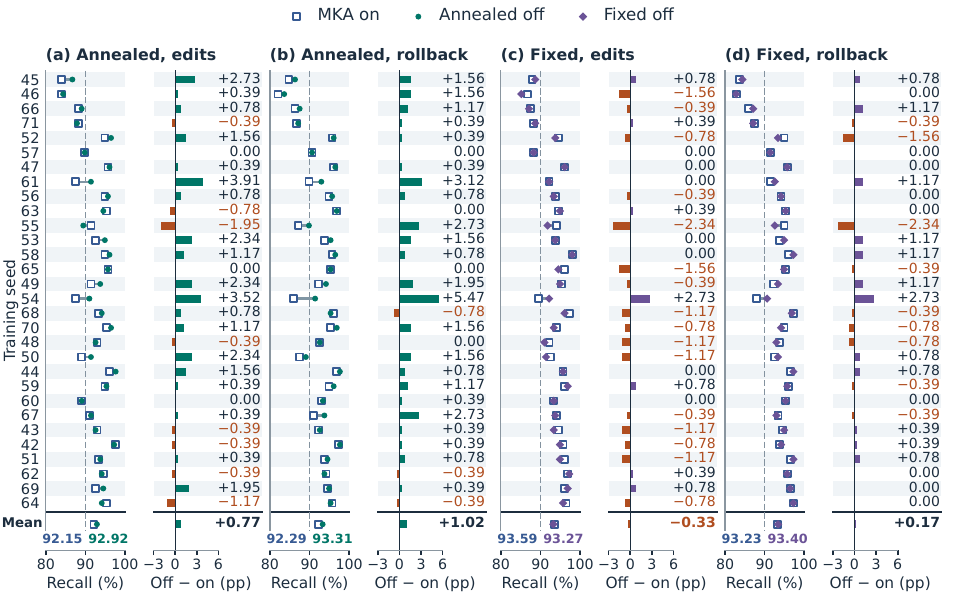}
\captionof{figure}{\textbf{Strict recall with and without MKA at the same weights.}
Rows follow Figure~\ref{fig:seeds}. Bars show off minus on in percentage points.
Orange indicates lower recall without MKA. The bottom row gives the 30-seed
means for on, off and their paired difference. The dashed line marks 90\%.}
\label{fig:mka_toggle}
\end{center}

\begin{center}
\small
\captionof{table}{\textbf{Correction schedule and inference at 40k.}
Top rows give strict recall (mean $\pm$ seed SD, \%). Below are paired
mean differences in pp with 95\% bootstrap intervals.}
\label{tab:removal}
\begin{tabular*}{\linewidth}{@{\extracolsep{\fill}}lcc@{}}
\toprule
Training and evaluation & After edits & After rollback \\
\midrule
Annealed, MKA on & $92.15\pm3.60$ & $92.29\pm4.17$ \\
Annealed, MKA off (main) & $92.92\pm3.33$ & $93.31\pm3.64$ \\
Fixed, MKA on & $93.59\pm3.19$ & $93.23\pm3.90$ \\
Fixed, MKA off & $93.27\pm3.16$ & $93.40\pm3.71$ \\
\midrule
Fixed off minus \GDN & $+4.70\ [3.87,5.57]$ & $+3.96\ [3.02,4.92]$ \\
Annealed off minus annealed on & $+0.77\ [0.30,1.26]$ & $+1.02\ [0.60,1.50]$ \\
Fixed off minus fixed on & $-0.33\ [-0.65,0.03]$ & $+0.17\ [-0.17,0.51]$ \\
Fixed off minus annealed off & $+0.35\ [-0.33,1.03]$ & $+0.09\ [-0.55,0.74]$ \\
\bottomrule
\end{tabular*}
\end{center}

The final row compares schedules with MKA disabled. Fixed strength
outperforms annealing on 18 seeds after edits and 12 after rollback,
with two ties and one tie, respectively. Both intervals include zero
and do not establish equivalence.

\clearpage
\setcounter{table}{0}
\setcounter{figure}{0}
\section{Recall by key count after training on up to 64 keys}
\label{app:keys}
\lead{Training.}
To examine ceiling effects, we extend the training grid to include
64 keys. For each example we sample the protected position uniformly
from the first quarter of the initial writes. MKA uses $W=2144$ and
the main schedule in Section~\ref{sec:task}, reducing the
correction strength from 0.30 at step 20k to zero at step 30k.
Both models train for 40k updates.

\lead{Evaluation with the same checkpoints.}
For each seed we evaluate the same two checkpoints at 32, 48 and
64 keys. All three conditions occur during training. We use 32 revision
passes and 256 shared pairs per size, with MKA disabled. The 48-key
row in Table~\ref{tab:keys64} uses a larger training grid and a longer MKA window
than the main experiment.

\vspace{4pt}\begingroup\centering
\small
\captionof{table}{\textbf{In-distribution strict recall after 32 passes}
(mean $\pm$ SD over 30 seeds, \%). RB denotes rollback. Changes are MKA
minus \GDN{} in percentage points with paired 95\% bootstrap intervals.}
\label{tab:keys64}
\setlength{\tabcolsep}{2pt}
\begin{tabular*}{\linewidth}{@{\extracolsep{\fill}}lcccc@{}}
\toprule
Test keys & \GDN & MKA & Mean change & SD change \\
\midrule
32 & $100.00\pm0.00$ & $99.97\pm0.10$ & $-0.03\ [-0.07,0.00]$ & $+0.10\ [0.00,0.15]$ \\
48 & $99.52\pm0.88$ & $99.77\pm0.28$ & $+0.25\ [-0.08,0.62]$ & $-0.60\ [-0.92,-0.16]$ \\
64 & $86.61\pm12.72$ & $90.92\pm4.54$ & $+4.31\ [0.36,9.09]$ & $-8.17\ [-12.77,-1.75]$ \\
\midrule
64 (RB) & $86.04\pm12.67$ & $90.72\pm4.63$ & $+4.67\ [0.81,9.27]$ & $-8.04\ [-12.23,-1.59]$ \\
\bottomrule
\end{tabular*}
\par\endgroup

\begin{center}
\includegraphics[width=\linewidth]{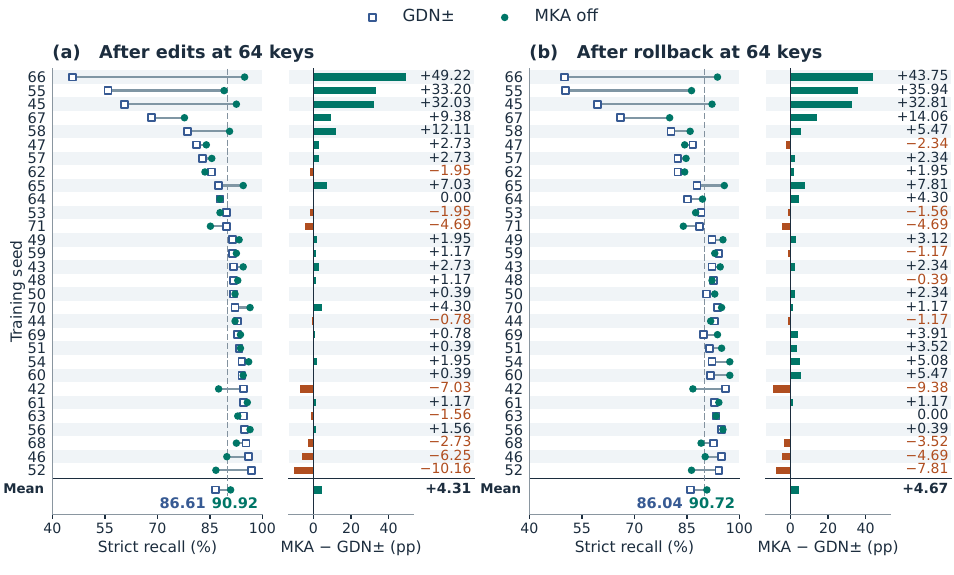}
\captionof{figure}{\textbf{Strict recall at 64 keys after edits and rollback.}
Both panels order seeds by \GDN{} recall after edits. Bars show MKA minus
\GDN{} in percentage points. Orange marks declines and the dashed line marks
90\% recall. The last row in each panel shows the means over all 30 seeds.}
\label{fig:keys64}
\end{center}

\lead{Ceiling effects and seed variability.}
Both models exceed 99.5\% at 32 and 48 keys. At 64 keys, MKA leads
on 20 seeds after edits and 19 after rollback, with one tie on each test.
After edits, the minimum rises from
45.70\% to 77.73\%, while the median rises from 91.80\% to 92.58\%.
In each arm, 17 seeds reach 90\% on both tests. The paired 95\%
intervals for the change in SD lie below zero both after edits
and after rollback at 64 keys.

\lead{Interpretation.}
Even with the number of passes fixed, each pass edits more keys as
the dictionary grows. The total number of edits is $32(N-1)$.
This comparison varies both quantities and cannot identify a
capacity limit.
\end{document}